\documentclass[letterpaper, 10 pt, conference]{ieeeconf}
\IEEEoverridecommandlockouts
\usepackage{graphicx}
\usepackage{booktabs}
\usepackage{amsmath,amssymb}
\usepackage{cite}
\usepackage{url}
\usepackage{xcolor}

\newcommand{\Dtwo}{D$^2$-VPR}

\title{\LARGE \bf Test-Batch Leakage in Cross-Image Visual Place Recognition: Implications for Benchmarking and Robotic Localisation}
\author{Azwad Raza Chowdhury%
\thanks{Code, per-query results and every test rule, with its date, amendments and deviations, are in the repository \protect\url{https://anonymous.4open.science/r/vpr-batch-leakage-E6D3}.}}

\begin{document}
\maketitle
\thispagestyle{empty}
\pagestyle{empty}

\begin{abstract}
Cross-image visual place recognition (VPR) models let the images of a test batch attend to each other. On benchmarks with order-paired query and database lists, the released evaluation code sorts both lists by file name, so corresponding query and database batches hold the same places. For CricaVPR, SuperVLAD and \Dtwo{}, shuffling only the query order lowers Recall@1 by 2 to 19 percentage points on AmsterTime, SPED and Nordland. Pre-registered tests attribute this largely to matched batch membership: matched batches of random places recover 89--122\% of it on AmsterTime and SPED, and inducing them on a diagnostic MSLS subset raises Recall@1 by 3 to 4 points for CricaVPR and SuperVLAD; on Nordland, route context also matters. The effect falls with batch size. Fair order changes the statistical outcome of 28 of 54 comparisons with single-image models, including 6 significant reversals. For a robot, the published order overstates accuracy at a cold start and with a short history; on recorded routes a Bayes filter largely hides model differences on dense maps, while sparse maps restore them. We release a three-stage audit that separates leakage from legitimate context.
\end{abstract}

\noindent\textbf{\textit{Index Terms}---Localization, deep learning for visual perception, performance evaluation and benchmarking.}

\section{Introduction}
A robot that recognises a place from a camera image can re-localise after a failure, close loops and correct drift~\cite{lowry2016survey}. Visual place recognition (VPR) matches a query image against a database of mapped images and is compared on public benchmarks by Recall@1 (R@1): the share of queries whose top database match is correct.

A recent family of models adds a \emph{cross-image encoder}: a transformer whose attention runs across the images of one batch, so that each image's descriptor depends on its batch-mates~\cite{lu2024cricavpr,lu2024supervlad,zhang2025d2vpr}. These models report large gains on benchmarks where each query has a designated database counterpart, such as Nordland and AmsterTime.

\begin{figure}[t]
\centering
\includegraphics[width=\columnwidth]{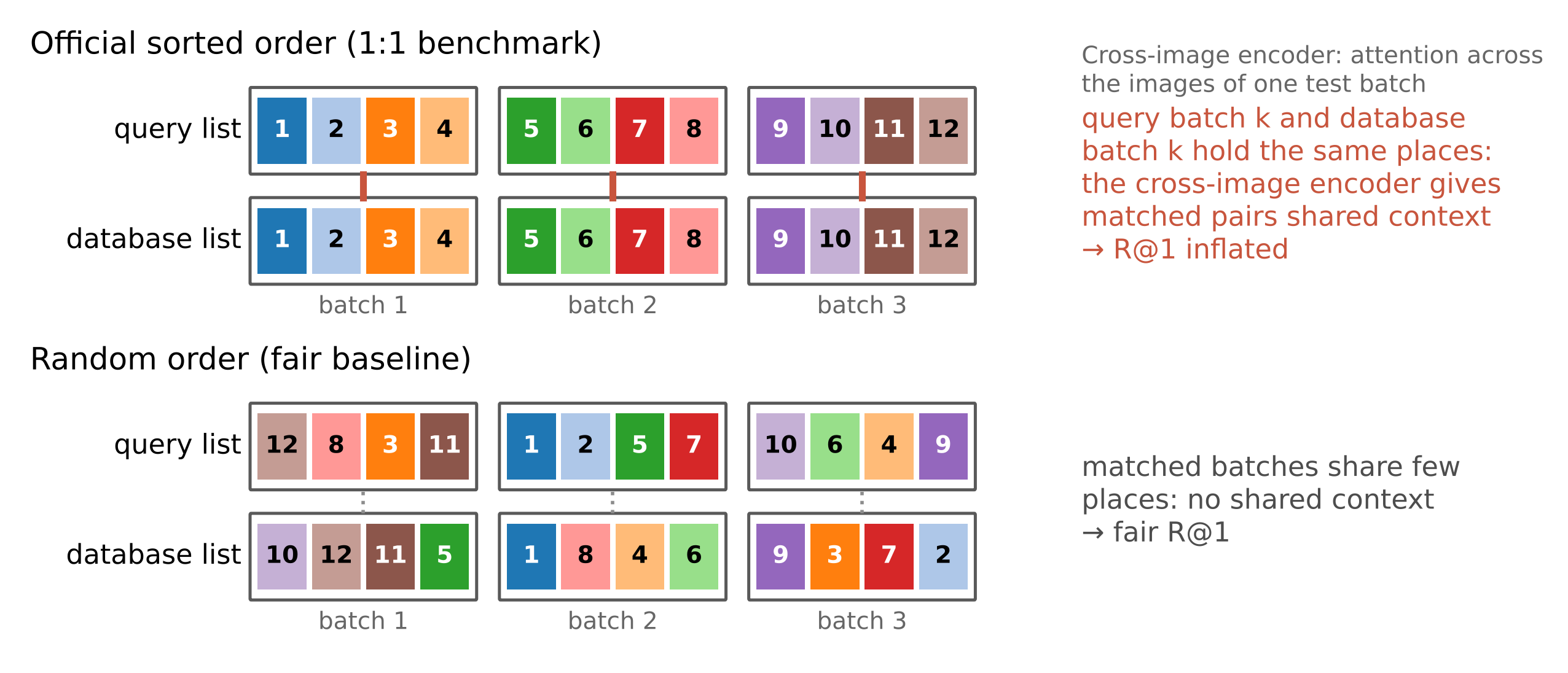}
\caption{Sorted 1:1 benchmarks align test batches. Coloured tiles are places; boxes are test batches. In the official sorted order (top), query batch $k$ and database batch $k$ hold the same places, so a cross-image encoder can give each matched pair shared context. In random order (bottom), matched batches share few places. Schematic: 12 places, batch size 4.}
\label{fig:schematic}
\end{figure}

A single-image model computes $d_i = f(x_i)$; a cross-image model computes $d_i = f(x_i, C_i)$, where $C_i$ is the set of other images in $x_i$'s batch. Its accuracy can therefore depend on how the evaluation forms $C_i$. The released code builds batches from file lists sorted by name, and on these benchmarks each query and its counterpart sit at the same index, so query batch $k$ and database batch $k$ hold images of the same places (Fig.~\ref{fig:schematic}). Matched images then share matched context, and information about the test correspondence enters the descriptors; we call this \emph{test-batch leakage}. A robot cannot build such batches: they need the correspondence it is looking for.

Batch dependence itself is known~\cite{lu2024cricavpr,wan2025scicevpr,jin2024edtformer}. Our contributions are:
\begin{enumerate}
\item On sorted 1:1 benchmarks, cross-image encoders are strongly order-dependent. We show with the authors' own code, dose-response and pre-registered tests that on non-sequential benchmarks matched batch membership accounts for nearly all of the difference, while on a sequential route, route context also matters. Inducing matched batches on a benchmark whose lists do not align reproduces the effect, and its size falls approximately with inverse batch size for all three architectures.
\item This changes benchmarking conclusions: fair order changes 28 of 54 comparisons with single-image models, and two of \Dtwo{}'s three printed encoder gains do not hold.
\item For a robot, the single-frame leaderboard overstates what it gets at a cold start or with a short image history; a simple tracking filter nearly erases the differences on a full map, but with a sparse map they return, and honest causal context can then help.
\end{enumerate}
We also release a three-stage audit; its first stage flags order dependence in minutes. Every confirmatory test was written down with its pass rule and committed before its run, and four sets were registered on OSF before running. We report all 43 rules, including the 16 that failed.

\section{Related Work}
\textbf{Cross-image VPR.} Most VPR models encode each image independently~\cite{berton2022cosplace,berton2023eigenplaces,alibey2023mixvpr,izquierdo2024salad,alibey2024boq,berton2025megaloc}. CricaVPR~\cite{lu2024cricavpr} correlates the images of a batch with a transformer encoder; SuperVLAD~\cite{lu2024supervlad} and \Dtwo{}~\cite{zhang2025d2vpr} add similar encoders, and CriSALAD~\cite{crisalad2025} adds one to SALAD.

\textbf{Known batch dependence.} CricaVPR's supplement reports that batch size one makes its encoder ineffective~\cite{lu2024cricavpr}. SuperVLAD sets the inference batch per dataset and credits batches that ``provide different images of the same place'' for its gains on Pitts30k and Nordland~\cite{lu2024supervlad}. Users of the CricaVPR code reported in 2024 that shuffling the Pitts30k test order lowers R@1 by about 3 points, and the maintainer confirmed that batch composition matters (GitHub issues \#7, \#9). SciceVPR shows that CricaVPR's R@1 on Tokyo 24/7 depends on the number and order of query images~\cite{wan2025scicevpr}; EDTformer and EfficientVPR report single-image variants of cross-image VPR models~\cite{jin2024edtformer,tang2026efficientvpr}, and descriptor dependence on batch-mates is noted elsewhere~\cite{kim2026invariant,kira2026anchored}. Using the test map on purpose, as reference-set fine-tuning does, is a different and legitimate setting~\cite{zaffar2025testtime}.

\textbf{What is new.} A recent paper by CricaVPR's authors leaves CricaVPR and SuperVLAD out of its comparisons because they correlate images of the same place~\cite{lu2025image}. No prior work traces the gain to the aligned layout of sorted 1:1 benchmarks, measures it where the largest gains are printed, tests its mechanism, or asks what it does to rankings and to robots. Batched inference remains in use: CriSALAD reports inference batch 16, though its test-time cross-image behaviour is not fully specified~\cite{crisalad2025}, and \Dtwo{} uses dataset-specific inference batch sizes~\cite{zhang2025d2vpr}.

\section{Setup}\label{sec:setup}
\textbf{The encoder.} Each model first computes, image by image, $T$ feature tokens of dimension $D$. For a test batch of $B$ images these form $X \in \mathbb{R}^{B\times T\times D}$, which the released code passes to a standard transformer encoder created with \texttt{batch\_first=False}. The first axis, the $B$ images, is therefore read as the sequence axis, and attention runs across the batch at each token position:
\begin{equation}
Y_{:,t} = \mathrm{Enc}\big(X_{1,t},\dots,X_{B,t}\big),\qquad t=1,\dots,T.
\end{equation}
The descriptor of image $i$ is the normalised, flattened $Y_{i}$.

\textbf{Models and data.} We test the three cross-image models with public weights (CricaVPR, SuperVLAD, \Dtwo{}) with their published batch sizes except where noted, plus nine single-image models~\cite{oquab2023dinov2,berton2022cosplace,berton2023eigenplaces,alibey2023mixvpr,izquierdo2024salad,izquierdo2024cliquemining,alibey2024boq,berton2025megaloc}. Benchmarks are the openly downloadable 1:1 sets (equal-length, order-paired lists) AmsterTime~\cite{yildiz2022amstertime}, SPEDTest~\cite{zaffar2021vprbench,chen2018sped}, Nordland test (27,592 pairs)~\cite{sunderhauf2013nordland} and Eynsham (23,935)~\cite{cummins2011fabmap2}, in the common format of~\cite{berton2022benchmark}, with MSLS-val~\cite{warburg2020msls} and SVOX~\cite{berton2021svox} as controls without query--database batch alignment. Correctness follows each benchmark's released ground truth (within 25\,m for most sets), which every reordering keeps. \Dtwo{} uses its published batch sizes (8, 3 and 128 on AmsterTime, SPED and Nordland) and runs without its PCA step (Section~\ref{sec:limits}). SuperVLAD's code uses batch 4 on SPED and 8 elsewhere; the main tests used 8 on SPED (our released-order R@1 92.1) and the pairing test uses 4 (93.1). The drop appears at both.

\textbf{Exact re-runs.} Everything before the encoder is computed image by image, so we cache the encoder's input tokens once and re-run only the encoder under any batching. This reproduces the full models' top-1 in official order on 100\% of queries, and a separately written implementation with its own batching and search loop reproduces the per-query results of the official and shuffled orders on all nine model--benchmark pairs (100\% agreement in 17 of 18 cases, one query differing in the last; pre-registered). \textbf{Statistics.} Paired differences use exact McNemar tests~\cite{mcnemar1947}, with Benjamini--Hochberg correction across comparisons~\cite{benjamini1995fdr}. Because queries in one batch share context and are not independent, we also resample whole official query batches (batch-cluster bootstrap) for the size of each drop, and use a moving-block bootstrap (blocks of 100) on sequential sets. Shuffled orders form different batches, so resampling official batches does not capture every source of dependence; the $p$-values should be read as approximate.

\textbf{Orders.} \emph{Official}: lists sorted by file name, as released. \emph{Random}: queries shuffled, database as released (10 seeds); where stated, both lists. \emph{Deployable}: each query is encoded with up to 15 preceding frames along the route (a causal window; fewer at a route's start), and the map in route-ordered batches of 16, as stored along a drive.

\section{The Leak and Its Cause}
\textbf{Size.} Random query order lowers R@1 for all three models on AmsterTime, SPED and Nordland, in every one of 90 runs (Table~\ref{tab:main}). These are 10 orders of the same test set per model and benchmark, not independent replications; resampling whole query batches gives 95\% intervals for the drop (both lists shuffled) of 2.2 [1.2, 3.4] points (SuperVLAD, SPED) to 15.6 [13.5, 17.8] (\Dtwo{}, AmsterTime), none including zero. On Eynsham, where we tested two models, the drop is smaller but significant; on MSLS-val it is small and inconsistent in sign, and on five SVOX conditions it is absent, as the layout predicts. Running the authors' own evaluation scripts with a shuffled query list reproduces the drop for all three models on AmsterTime and SPED, by more than the 95\% Wilson half-width; the scripts needed only a small compatibility wrapper for current libraries.

\begin{table}[t]
\caption{R@1 (\%): off., the official sorted order; rand., the range over 10 random query orders (database in official batching).}
\label{tab:main}
\centering
\setlength{\tabcolsep}{3.5pt}
\begin{tabular}{@{}lcccccc@{}}
\toprule
 & \multicolumn{2}{c}{AmsterTime} & \multicolumn{2}{c}{SPED} & \multicolumn{2}{c}{Nordland}\\
Model (batch) & off. & rand. & off. & rand. & off. & rand.\\
\midrule
CricaVPR (16) & 64.3 & 54.0--55.7 & 92.1 & 88.0--89.1 & 91.0 & 72.4--72.7\\
SuperVLAD (8) & 63.6 & 54.6--56.1 & 92.1 & 89.5--90.0 & 91.6 & 82.3--82.6\\
\Dtwo{} (8/3/128) & 63.0 & 44.3--45.6 & 91.4 & 75.3--78.3 & 87.3 & 79.7--79.9\\
\bottomrule
\end{tabular}
\end{table}

\textbf{Both sides require corresponding batch membership.} Shuffling only the queries or only the database removes all of the gain (CricaVPR on AmsterTime: 64.5 with both sorted in that run, 54.2 to 55.6, means of three seeds, with either side or both random). Keeping one side sorted preserves none of the gain.

\begin{figure*}[t]
\centering
\includegraphics[width=\textwidth]{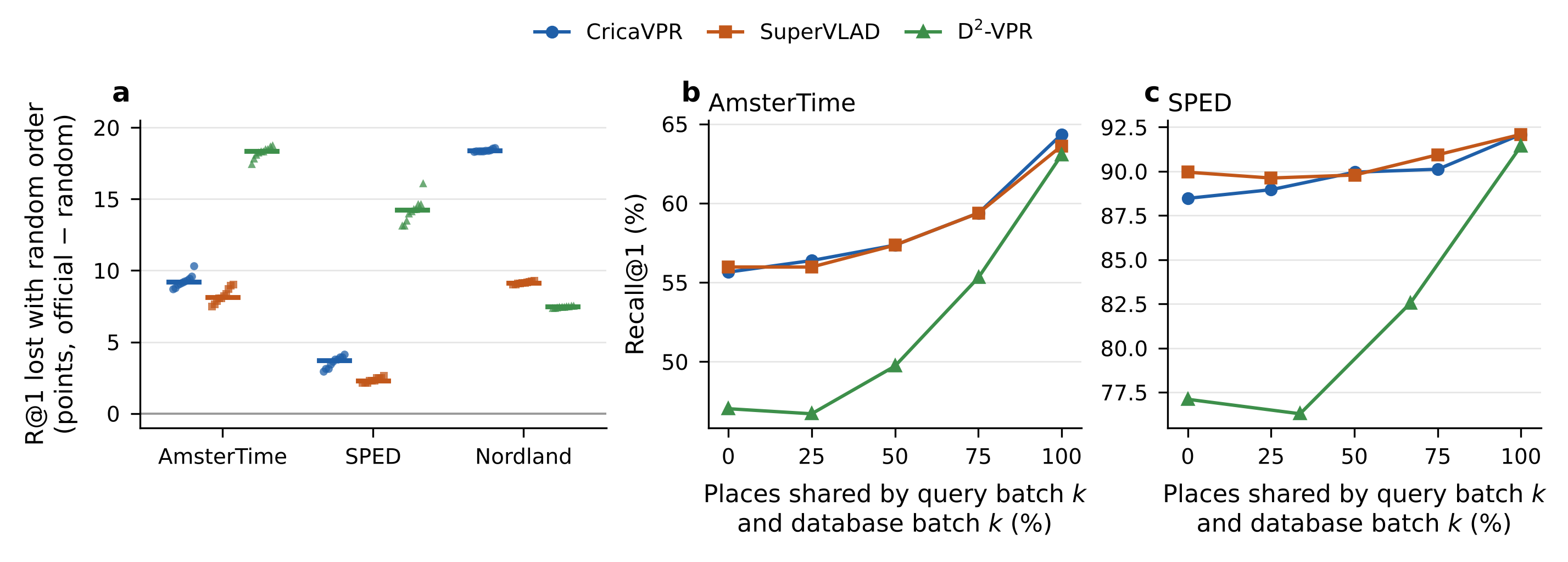}
\caption{The leak is real and grows with the places that matched batches share. (a) R@1 lost when the query list is randomly reordered (database in official batching), one dot per seed (10 seeds), bar at the median; all 90 runs lose. (b, c) R@1 as the share of places held by both query batch $k$ and database batch $k$ rises from 0\% to 100\%, query batches fixed in official order (pre-registered).}
\label{fig:cause}
\end{figure*}

\textbf{Dose-response.} We kept the query batches in official order and rebuilt each database batch so that it holds exactly $m$ of the places in its matched query batch. R@1 rises with $m$ for all three models on AmsterTime and SPED (Fig.~\ref{fig:cause}b--c), with only small dips between neighbouring steps: from 55.7 to 64.3 for CricaVPR on AmsterTime and from 47.0 to 63.0 for \Dtwo{}. At batch size one, official and random order give identical results.

\textbf{Pairing or route context?} On a route, a sorted list also groups neighbouring frames, which a robot driving along it would legitimately have. To separate the two, a pre-registered test compares four orders: (A) official; (B) a \emph{joint} random partition, in which random sets of places form batches and each query batch is matched with the database batch of the same places, so the pairing is intact but route order is gone; (C) both lists shuffled independently; (D) queries sorted, database shuffled. Table~\ref{tab:pairing} reports the share of the official gain that the pairing alone recovers, $(B-C)/(A-C)$. On AmsterTime and SPED it is 0.89 to 1.22 for all three models ($p<10^{-5}$, both seeds): the gain is the matched batch membership. On Nordland it is 0.84 for SuperVLAD, 0.49 for CricaVPR and 0.05 for \Dtwo{} at its batch of 128: much of the official-order advantage there is not recovered by matched random batches, particularly for \Dtwo{}, which suggests a substantial role for route-coherent context. The share is a descriptive ratio, not an exact causal decomposition, since pairing and route coherence may interact. The pre-registered rule (a share of at least half in 8 of 9 cases) failed: 7 of 9 met it. Sorted queries alone (D) never help (Nordland CricaVPR: 77.7 vs 83.5 for C). Shuffling the positions of images inside each batch of B changes no top-1 result in any of the nine cases: the encoder uses which images share a batch, not where they sit.

\begin{table}[t]
\caption{Pairing vs route context (R@1, \%, mean of two seeds). A official; B joint random partition (pairing kept, route order removed); C both lists shuffled independently. Share = $(B-C)/(A-C)$.}
\label{tab:pairing}
\centering
\setlength{\tabcolsep}{3pt}
\begin{tabular}{@{}llcccc@{}}
\toprule
Model & Set & A & B & C & Share\\
\midrule
CricaVPR & AmsterTime & 64.3 & 63.4 & 55.6 & 0.89\\
 & SPED & 92.1 & 91.8 & 88.6 & 0.91\\
 & Nordland & 91.0 & 87.2 & 83.5 & 0.49\\
SuperVLAD & AmsterTime & 63.6 & 64.2 & 56.0 & 1.08\\
 & SPED & 93.1 & 93.8 & 89.7 & 1.22\\
 & Nordland & 91.6 & 90.7 & 86.4 & 0.84\\
\Dtwo{} & AmsterTime & 63.0 & 61.6 & 47.4 & 0.91\\
 & SPED & 91.4 & 93.3 & 77.1 & 1.13\\
 & Nordland & 87.3 & 82.9 & 82.7 & 0.05\\
\bottomrule
\end{tabular}
\end{table}

\textbf{Induced matching on a benchmark that does not align.} On MSLS-val we built a diagnostic gallery: taking queries in a random order (seed 0), each was assigned the first of its valid positives, in database file order, not yet assigned to another query. All 740 queries received one, and the gallery consists of these 740 designated images only; the other database images are left out. A retrieval counts as correct for any of a query's standard positives that is in this gallery, so positives are not reduced to the designated one. On the same 740 queries and 740 gallery images we formed batches in two ways that share every database descriptor exactly: (M) database batch $k$ holds the designated matches of query batch $k$; (U) the same database batches, with queries batched in an independent random order. Only the query batching differs. This is a diagnostic intervention on a reduced gallery, not an evaluation protocol (configuration and code in the repository). M exceeds U by 4.1 points for CricaVPR (80.6 vs 76.6) and 3.2 for SuperVLAD (83.0 vs 79.7), $p<10^{-5}$ at both seeds, while single-image MegaLoc scores 82.8 throughout. \Dtwo{} at its MSLS batch of 128 gains nothing (78.5 in both), as on Nordland, so the pre-registered rule requiring all three models failed. For the two models with small batches, the effect follows the matching, not a benchmark's file order.

\begin{figure}[t]
\centering
\includegraphics[width=\columnwidth]{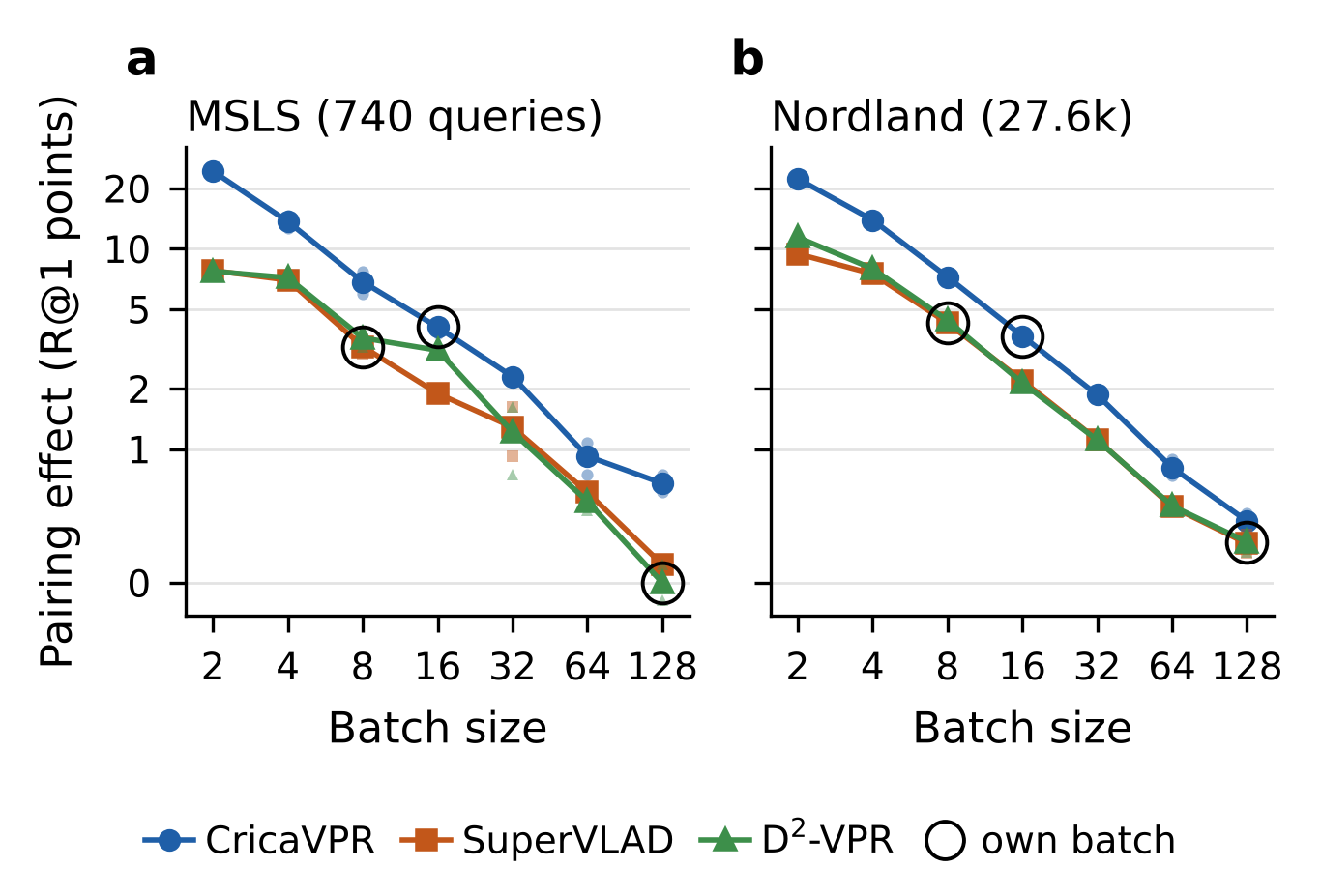}
\caption{The pairing effect falls with batch size for all three architectures (pre-registered). Recall@1 with matched random batches minus Recall@1 with the same database batches and queries batched independently; lines: mean of two seeds, small dots: each seed; rings: each model's own batch size. (a) MSLS-val diagnostic subset, 740 queries; (b) Nordland, 27{,}592 queries. Vertical axis linear below 1 point, logarithmic above.}
\label{fig:sweep}
\end{figure}

\textbf{Batch-size dependence across architectures.} Because \Dtwo{} runs at batch 128 and the other two at 16 and 8, model and batch size were confounded. A pre-registered sweep ran all three models at batch sizes 2 to 128, on the MSLS subset and on Nordland, comparing matched random batches with the same database batches and unmatched queries (Fig.~\ref{fig:sweep}). The pairing effect falls steadily with batch size for every model, from 8 to 24 points at $B=2$ to under one point at $B=128$. Over $B=2$ to 64 it is described well by $\Delta_{\mathrm{pairing}}(B)\approx c\,B^{-\alpha}$ with $0.73\le\alpha\le0.95$ across the six model--dataset cases; this is a descriptive fit over the tested range (three models, two datasets, two seeds), not a law, and at $B=1$ the effect is zero by construction. At $B=8$, \Dtwo{} gains 3.6 points on MSLS ($p\le 2\times10^{-5}$), as much as SuperVLAD: its negligible effect at its own batch is strongly influenced by batch size, though architecture, training and data may still affect the size of the effect. At $B=128$ the effect is not significant on the 740 MSLS queries (+0.7 and +0.1 for CricaVPR and SuperVLAD, so that rule failed) but remains significant on Nordland's 27{,}592 queries for all three models (+0.3 to +0.5). Keeping the queries fixed and shuffling the database instead gives the same curves. The evaluation batch size thus strongly influences how much a cross-image model can draw from matched batches.

\textbf{Inside the encoder.} For each official batch pair we averaged the first layer's attention weights over heads and token positions, giving a $B\times B$ matrix for the query batch and one for the database batch. Their off-diagonal entries correlate (mean $r$ = 0.11 to 0.55 across models and sets) and the correlation falls to zero or below when the database images are reordered so that none keeps its position ($r - r'$ = 0.12 to 0.83, all six 95\% intervals above zero). The encoder sees each matched pair through corresponding sets of batch-mates. Which queries this flips varies: per batch, the attention match does not predict the gain, and a test of one shared per-query mechanism failed. This attention evidence supports the account above but does not by itself establish it; we claim the cause, not a single internal mechanism.

Shuffling both lists turns 118 of CricaVPR's correct AmsterTime answers wrong and 14 wrong answers correct.

\section{Consequences for Published Conclusions}
\begin{figure*}[t]
\centering
\includegraphics[width=\textwidth]{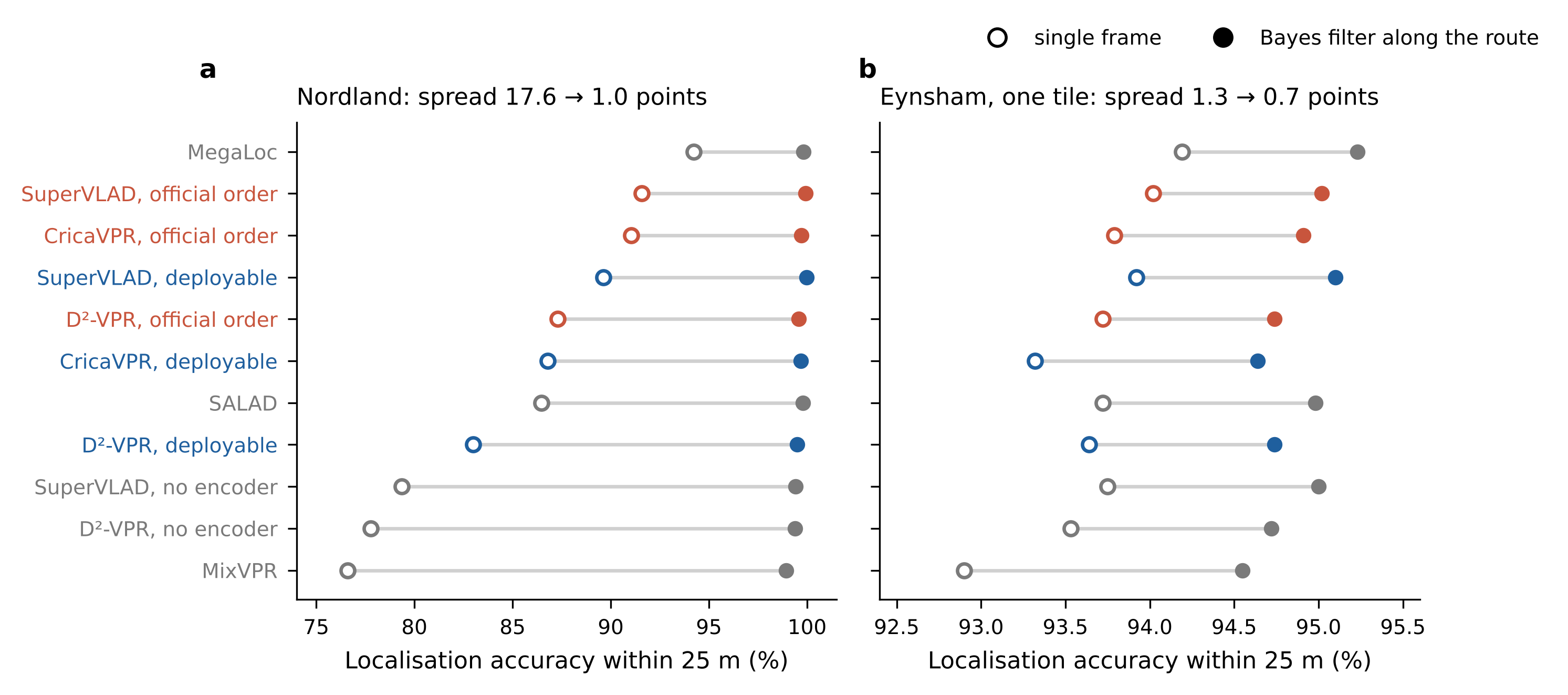}
\caption{What a robot gets: single-frame accuracy (open circles) against the accuracy of a Bayes filter along the route (filled), within 25\,m, for three single-image models and two cross-image models without their encoder (grey), the three cross-image models in deployable form (blue) and in the published order (red). The filter nearly erases the single-frame gaps on these full maps. (a) Nordland test, all 27,592 frames. (b) Eynsham, the queries and map of one camera tile.}
\label{fig:robot}
\end{figure*}

\textbf{Rankings.} On AmsterTime and SPED we compared each cross-image model with each of the nine single-image models, in official order and with both lists shuffled (two seeds). Exact McNemar tests are BH-corrected over the 54 pairs separately for the official order and each seed; a lead or loss under fair order counts only if significant ($q<0.05$) at both seeds. This full comparison was added after our committed (not registered) nine-pair test. Independent random batching changes the statistical comparison outcome in 28 of 54 pairs, including 6 significant ranking reversals, where the encoder model is significantly ahead in official order and significantly behind under fair order (CricaVPR vs SALAD on AmsterTime; \Dtwo{} vs SALAD, CliqueMining and BoQ-R50 on AmsterTime and vs MixVPR and BoQ-R50 on SPED). All six persist in a post-hoc batch-cluster bootstrap (10{,}000 resamples of whole batches, rebuilt per shuffled order; per pair, uncorrected). In 8 pairs a significant official lead no longer meets the two-seed criterion, and in 14 a non-significant official difference becomes a significant loss. These are changes in test outcomes, not effect sizes. The encoder model stays significantly ahead in 24 pairs, and 2 are non-significant in both orders. On Nordland, deployable evaluation keeps CricaVPR above MixVPR (86.8 vs 76.6) and BoQ-R50 (83.1) and close to SALAD (86.5). On a fair leaderboard of all 12 models on AmsterTime (mean of two seeds), the three cross-image models fall from 1st--3rd to 5th, 6th and 10th. Table~\ref{tab:claims} shows which published gains survive fair evaluation.

\begin{table*}[t]
\caption{Published claims under fair evaluation. Printed values from the paper making each claim (e.g.\ MixVPR's 76.2 as printed by CricaVPR~\cite{lu2024cricavpr}); ours: both lists shuffled, or deployable (causal windows of 16, route-ordered map). \Dtwo{} without its encoder measured by us (pre-registered); in official order its encoder gain over that is +13.8 (AmsterTime) and +5.6 (SPED).}
\label{tab:claims}
\centering
\setlength{\tabcolsep}{3pt}
\begin{tabular}{@{}llll@{}}
\toprule
Claim & Printed & Fair (ours) & Status\\
\midrule
CricaVPR $>$ EigenPlaces, AmsterTime & 64.7 vs 48.9 & random: 55.3--55.9 vs 48.9 & holds, smaller\\
CricaVPR $>$ MixVPR, Nordland & 90.7 vs 76.2 & deployable: 86.8 vs 76.6 & holds, smaller\\
SuperVLAD encoder gain, Nordland & credited to batch-mates & deployable: +10.3 (official +12.2) & holds, smaller\\
\Dtwo{} encoder gain, AmsterTime & +13.8 & random: 47.4 vs no encoder 49.2 & does not hold\\
\Dtwo{} encoder gain, SPED & +4.9 & random: 77.1 vs no encoder 85.8 & does not hold\\
\Dtwo{} encoder gain, Nordland & +9.5 & deployable: +5.2 & about half\\
\bottomrule
\end{tabular}
\end{table*}

\textbf{Retrieved context does not recover the gain.} We tested whether a query's own retrieved candidates, which are visually related to it and available at test time, recover the official-order gain. We encoded each image alone (batch 1), took the query's top 15, encoded the query with them in one batch of 16 and re-ranked those 15. Re-ranking beats batch 1 for at least two models on AmsterTime, SPED and Eynsham. But in only 4 of those 7 cases does it beat a control with 15 random map images as context; for CricaVPR and \Dtwo{} it lowers R@1 on Nordland and MSLS-val; and on AmsterTime, SPED and Nordland it never reaches official order (largest gap: \Dtwo{} on AmsterTime, 48.7 vs 63.0). On Eynsham and MSLS-val, re-ranking marginally exceeds official order for one model each (\Dtwo{}, 92.2 vs 92.1, and SuperVLAD, respectively), but nowhere does it recover the large advantages of AmsterTime, SPED and Nordland. Single-image MegaLoc beats every re-ranked setup on all five sets. Batch 1 is too harsh a reference, as it also removes legitimate context. Random order keeps batch processing without the alignment and is not significantly worse than re-ranking in 10 of 15 cases, so it is a fair baseline.

\section{What a Robot Gets}
We consider three situations in which a robot uses VPR, each gaining differently from the encoder (Table~\ref{tab:three}).

\textbf{Cold start.} A robot with no usable image history, for example after start-up or after losing track of its past frames, encodes its current image alone: the cross-image encoder sees a batch of one. On Nordland this gives 80.5 for CricaVPR, 85.7 for SuperVLAD and 77.7 for \Dtwo{}, well below their published order and 8.6 to 16.5 points below single-image MegaLoc (94.2).

\textbf{Short history.} With its own 15 preceding frames as context (deployable), single-frame R@1 is 86.8, 89.6 and 83.0, still below published order and 4.6 to 11.2 points below MegaLoc (Fig.~\ref{fig:robot}a, open circles). On Eynsham, a separate route, the encoder's deployable gain over the same model without it is at most about one point, and no encoder setup outperforms MegaLoc (94.0). MegaLoc exceeds the strongest encoder setup (SuperVLAD with a route-ordered map, 93.8) by 0.14 points, but the difference is not significant (95\% interval $-0.09$ to $0.37$), so our pre-registered rule that MegaLoc significantly beats every encoder setup was not satisfied.

\begin{table}[t]
\caption{Three robot situations on Nordland: single-frame R@1 at a cold start (batch of one) and with a short history (causal window of 16), localisation accuracy of the tracking filter, and R@1 in the published order (\%).}
\label{tab:three}
\centering
\setlength{\tabcolsep}{3pt}
\begin{tabular}{@{}lcccc@{}}
\toprule
Model & Cold start & History & Tracking & Published\\
\midrule
CricaVPR & 80.5 & 86.8 & 99.7 & 91.0\\
SuperVLAD & 85.7 & 89.6 & 99.96 & 91.6\\
\Dtwo{} & 77.7 & 83.0 & 99.5 & 87.3\\
MegaLoc (single-image) & 94.2 & 94.2 & 99.8 & 94.2\\
SALAD (single-image) & 86.5 & 86.5 & 99.8 & 86.5\\
MixVPR (single-image) & 76.6 & 76.6 & 98.9 & 76.6\\
\bottomrule
\end{tabular}
\end{table}

\textbf{Tracking along a mapped route.} We ran an untuned discrete Bayes filter: the state is a position along the map, each step moves 0 to 3 map images forward (probabilities 0.1, 0.5, 0.3, 0.1) with a 1\% chance of a uniform jump, and each frame's likelihood is $\exp(z)$, $z$ being its cosine similarities standardised over the map. The filter removes nearly all differences between models, leaked or honest (Fig.~\ref{fig:robot}, filled circles): on Nordland a single-frame spread of 17.6 points becomes 1.0, and on one Eynsham camera tile 1.3 becomes 0.7. Halving or doubling the likelihood's sharpness gives the same picture. A pre-registered set of harder conditions on Nordland did not separate the models either: with only every 5th or 10th frame observed and mapped (99.5--99.9\% localisation accuracy), five kidnappings that skip 2,000 frames ahead (99.0--99.9\%) or 20 gaps of 50 unobserved frames (96.9--98.0\%), all 11 setups stay within 0.4, 0.9 and 1.1 points, against the 5 points our rule required, and every setup recovers from a kidnapping within a median of 1 to 3 observed frames. On Eynsham (not covered by the rule), every 10th frame separates them somewhat: 86.2 to 91.1\%. These numbers use causal windows over the observed frames only and a map encoded from the kept images only; a first run that reused full-stream descriptors gave the same Nordland picture, with slightly lower encoder accuracy. The filter does depend on the images: with motion alone it localises 0.1\% of Nordland frames.

\begin{figure}[t]
\centering
\includegraphics[width=\columnwidth]{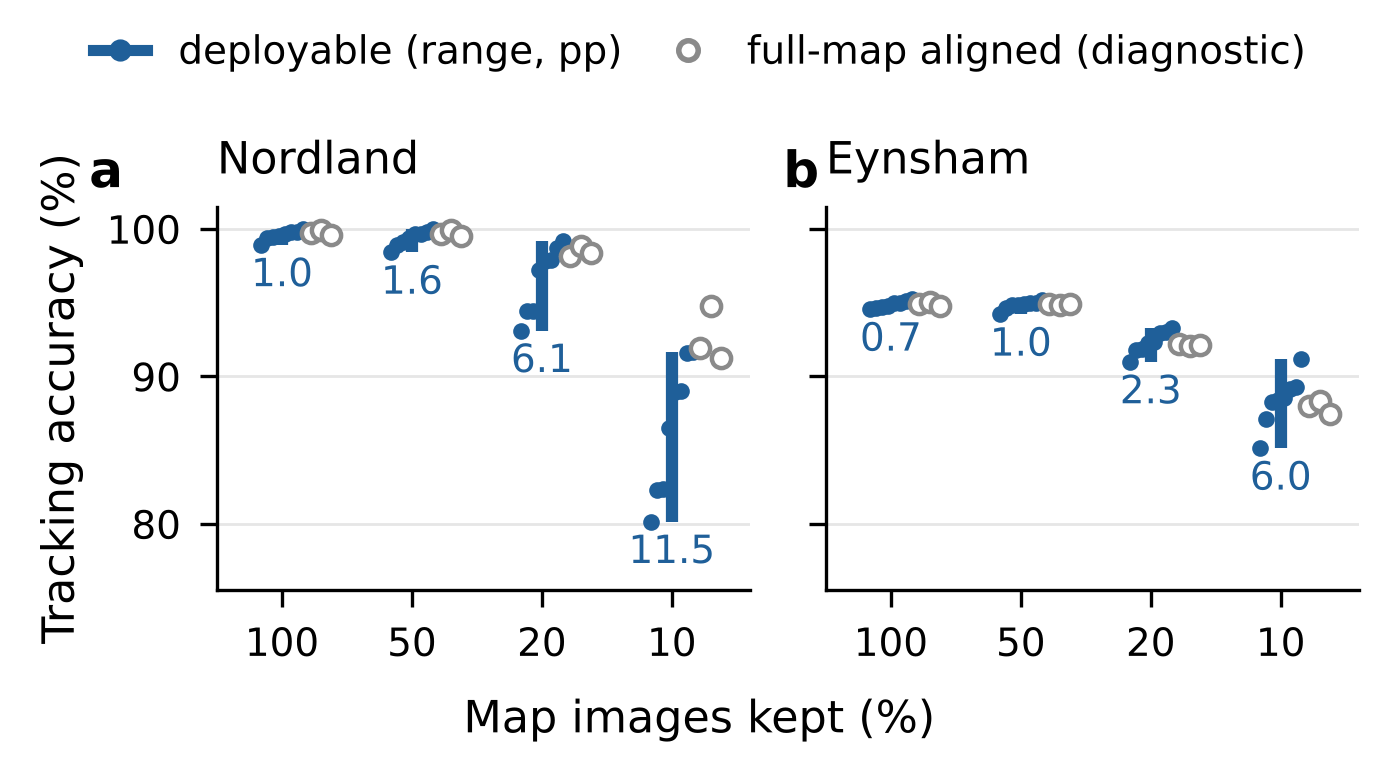}
\caption{A sparse map brings model differences back. Tracking accuracy per setup as the map is thinned. Filled: eight deployable or single-image setups (bar and number: their range in points). Open: three full-map aligned setups, diagnostic only.}
\label{fig:sparse}
\end{figure}

\textbf{Sparse maps.} A map stored at every image is generous. Keeping every 2nd, 5th or 10th map image (pre-registered), the deployable setups' tracking accuracy spreads by 1.6, 6.1 and 11.5 points on Nordland and by 1.0, 2.3 and 6.0 on Eynsham (Fig.~\ref{fig:sparse}). With 10\% of the map, MegaLoc and deployable SuperVLAD reach 91.6\%, deployable CricaVPR 88.9\%, deployable \Dtwo{} 86.5\% and MixVPR 80.2\%. Here honest context can pay: with 20\% and 10\% of the map, deployable SuperVLAD's single-frame R@1 is significantly above MegaLoc's (71.5 vs 68.9 and 53.0 vs 47.7) and 10.9 and 7.0 points above SuperVLAD without its encoder, so our rule that MegaLoc beats every deployable encoder setup at every map density failed. The official-order setups were encoded in their full aligned batches before the map was thinned, so they keep the context of partners no longer in the map; they score highest at 10\% (up to 94.8\%), which we read only as the earlier leak persisting in the descriptors, not as a sparse-map result. On Nordland every frame keeps a positive at all densities; on Eynsham only 70.6\% do at 10\%.

On routes other than these long repeated drives, a branching network or stronger appearance change may separate the models more, as a sparse map already does.

\section{Recommendations and Audit}
(1) Report how test lists are ordered and batched. (2) Evaluate order-dependent models in random order (several seeds) or causally. (3) Compare with the same model without its cross-image path and with a strong single-image model. (4) Benchmark maintainers: specify independent random query and database orders for 1:1 benchmarks, keeping route order for causal use.

We organise the tests of this paper as a three-stage audit of paired per-query comparisons with exact McNemar tests. \emph{Stage 1, batch sensitivity:} released order vs both lists shuffled; a batch-independent model should show no systematic difference. \emph{Stage 2, correspondence sensitivity:} matched random batches vs independent random batches (Table~\ref{tab:pairing}), and, where lists do not align, the induced-matching test; a difference identifies a contribution of matched batch membership beyond batch content alone. \emph{Stage 3, deployment validity:} the deployable protocol (Section~\ref{sec:setup}) against the same model without its cross-image path and a strong single-image model. Stage 3's causal form applies where sequential observations are available; for non-sequential settings, single-image encoding or retrieval-conditioned context that does not use the ground-truth correspondence is the counterpart. Only Stage 3 numbers should be reported as what a robot gets. A negative Stage 1 result does not establish descriptor independence, since batch-dependent changes may leave retrieval rankings unchanged. On 12 models, AmsterTime and SPED, the nine single-image models changed by at most 0.16 points (every $p \ge 0.625$) and the three cross-image models dropped by 2.0 to 15.7 points (every $p \le 0.0018$, both seeds). A rule that also required each drop to exceed the Wilson half-width missed SuperVLAD on SPED for one seed (1.97 vs 2.16 points), so the audit reports the $p$-value and the drop rather than a single threshold. Stage 2 needs the ground-truth correspondence and causal Stage 3 the route order, both available on the benchmarks where we applied them.

\section{Limitations}\label{sec:limits}
Robot tests use recorded routes, not live operation; branching routes and closed-loop systems remain future work. We test three models with public weights, two from one group, as no public implementation of another independent cross-image model (e.g.\ CriSALAD~\cite{crisalad2025}) was available to us; the hazard may arise in any test-time method whose output for one image depends on other test images. Pitts30k and Tokyo 24/7 need permission to download and were not tested; the public Pitts30k report above suggests a smaller effect. \Dtwo{} is evaluated without its PCA step, as we found no openly released PCA training set; it still reproduces its printed values within our 95\% Wilson intervals except on Nordland (87.3 vs 86.6). \Dtwo{}'s negligible pairing advantage at its batch of 128 largely reflects its batch size (Fig.~\ref{fig:sweep}); why its large-batch official gain on Nordland needs route order is open.

\textbf{Rules before runs.} Each of 43 confirmatory rules was dated and committed before its run. Four sets, covering all tests marked pre-registered above, were registered on OSF before running. One set (attention, re-ranking, robot loop, audit) was committed before its first result but not registered, so we do not call it pre-registered. Twenty-six rules passed, sixteen failed and one could not be run; the repository lists all, with their dates, amendments and technical deviations. Analyses added afterwards, such as the 54-pair comparison, are marked post hoc.

\section{Conclusion}
Cross-image encoders let the images of a batch provide context for each other. On sorted 1:1 benchmarks they are also given part of the answer: the test lists put each query's match in the corresponding database batch. Removing that alignment lowers R@1 by up to 19 points and changes the statistical outcome of 28 of 54 comparisons with single-image models. On the non-sequential benchmarks this order-dependent difference is recovered almost entirely by matched batch membership; on Nordland matched batches recover 5\% to 84\% of it, depending on the model, which points to route-coherent context as well. A robot at a cold start or with a short history gets less than the leaderboard promises; tracking on a dense map largely hides the differences and a sparse map brings them back, where honest context can help. Models may use context; the evaluation should offer only context a robot would have.

\section*{Acknowledgment}
During the preparation of this work, the authors used Claude (Anthropic) to assist with manuscript editing and formatting. After using this tool, the authors reviewed and edited the content as needed and take full responsibility for the content of the manuscript.

\bibliographystyle{IEEEtran}
\bibliography{refs}

\end{document}